\documentclass[11pt,a4paper]{article}

\usepackage[T1]{fontenc}
\usepackage{tgtermes}
\usepackage[hmargin=25mm,top=23mm,bottom=25mm]{geometry}
\usepackage{amsmath,amssymb,amsthm}
\usepackage{graphicx,booktabs}
\usepackage[font={small,it},labelfont=bf,labelsep=period]{caption}
\usepackage{xcolor,fancyhdr}
\definecolor{navy}{HTML}{143D77}
\usepackage[numbers]{natbib}
\usepackage{microtype}
\usepackage[hidelinks]{hyperref}
\hypersetup{
    pdftitle={When Does a Spare Arm Steady the Torso? Reach-Dependent Counterbalancing on a
    Full-Size Humanoid with Learned Locomotion Policies},
    pdfauthor={Yutong Zhang, Alessandro Roncone, Nikolaus Correll}
}
\theoremstyle{definition}
\newtheorem{proposition}{Proposition}

\makeatletter
\renewcommand{\@seccntformat}[1]{\csname the#1\endcsname.\enspace}
\renewcommand{\section}{\@startsection{section}{1}{0pt}
    {-2.8ex plus -.6ex minus -.2ex}{1ex plus .2ex}
    {\normalfont\large\bfseries\color{navy}}}
\renewcommand{\subsection}{\@startsection{subsection}{2}{0pt}
    {-2.2ex plus -.5ex minus -.2ex}{.7ex plus .1ex}
    {\normalfont\normalsize\itshape\bfseries\color{navy}}}
\renewcommand{\maketitle}{%
    \thispagestyle{empty}
    \begingroup
    \raggedright
    {\footnotesize\bfseries\color{navy}\textls[120]{AUTHOR PREPRINT}\par}
    \vspace{12pt}
    {\fontsize{18}{20}\selectfont\color{navy}\@title\par}
    \vspace{10pt}
    {\normalsize\@author\par}
    \endgroup}
\makeatother
\renewenvironment{abstract}
    {\par\addvspace{16pt}\small\noindent{\bfseries\color{navy}Abstract}\par\noindent}
    {\par\addvspace{5pt}}

\title{\bfseries When Does a Spare Arm Steady the Torso?\\Reach-Dependent Counterbalancing on a
    Full-Size Humanoid with Learned Locomotion Policies}
\author{
    Yutong Zhang\textsuperscript{1}, Alessandro Roncone\textsuperscript{1} and
    Nikolaus Correll\textsuperscript{2,*}
}
\date{}

\begin{document}

\maketitle
\vspace{6pt}
\begingroup
    \footnotesize\raggedright
    \textsuperscript{1}Department of Computer Science, University of Colorado Boulder, Boulder, CO, USA\\
    \textsuperscript{2}Department of Aerospace and Mechanical Engineering, University of Notre
    Dame, Notre Dame, IN, USA\\[4pt]
    \textsuperscript{*}Corresponding author: Nikolaus Correll. E-mail:
    \href{mailto:ncorrell@nd.edu}{\textcolor{navy}{ncorrell@nd.edu}}.
    \par
\endgroup

\begin{abstract}
When a standing humanoid moves one arm along a prescribed path, the reaction tilts and turns its
torso. We ask when the other arm, used as a counter arm, reduces this sway on a full-size
humanoid with a fixed learned locomotion policy. Reducing the robot to a double inverted
pendulum with a hip, we show that the counter arm's weight holds at most 15\,N\,m against the
57--115\,N\,m the soles allow, and that its momentum only redistributes the disturbance in time.
For a policy that partly anticipates the arm motion and also responds to the counter arm, we
derive sufficient conditions for the counter arm to reduce or increase sway, expressed in terms
of two sway amplitudes. We tested a controller that drives the counter arm from the planned arm
velocity and measured feedback on a Unitree H1-2 with two learned locomotion policies, FAME and
ALMI, on 20 prescribed trajectories in 160 runs. During the prescribed motion, the counter arm
reduced sway in 54 of 80 paired comparisons and on 12 of 20 trajectories (median change across
trajectories $-0.078^\circ$, exploratory $p=0.114$). The benefit depended on both the trajectory
and the policy. In 44 of the 54 comparisons with lower sway, peak torso angular rate increased
during manipulation. These results highlight the need to consider both sway and rotation rate
when deciding whether to engage the counter arm.
\end{abstract}

\section{Introduction}
\label{sec:introduction}

A robot arm on a fixed base passes the reaction to its motion, and the weight of its payload,
through its mount into the ground. A humanoid stands on two feet, so the same reaction and
weight act on a body that can tilt and turn. When a standing humanoid moves one arm or lifts a
load, the rest of its body has to compensate; otherwise the torso sways, moving the head and the
base of the manipulation arm.

Two parts of the body can compensate. The legs apply torque at the ankles and hips, within the
limits set by the soles and the motors. The free arm can also contribute by shifting the
whole-body center of mass and redistributing angular
momentum~\cite{nakada2010learning,zhang2014balance}.

Humanoid arm motion is controlled in one of two ways. Learned whole-body controllers such as
BeyondMimic~\cite{liao2025beyondmimic} and SONIC~\cite{luo2026sonic} coordinate the arms, torso,
and legs to track human motions, but give only limited control over the exact motion of the arm.
In tasks such as extracting a part from a fixture, the hand must follow a prescribed path that a
planner has checked for collisions. Controllers that decouple the upper and lower body allow
this: a conventional controller executes the arm trajectory while a learned locomotion policy
keeps the robot balanced. FAME conditions its standing policy on upper-body configuration and
hand forces~\cite{pudasaini2026fame}, and ALMI trains its locomotion policy against adversarial
upper-body motion~\cite{shi2026adversarial}.

With either kind of controller, the legs respond to the arm's motion as it happens. The response
moves the lower body, and the torso sways. In single-arm tasks the free arm is usually held near
a nominal posture, so it does not help.

\begin{figure}[t]
\centering
\includegraphics[width=\linewidth]{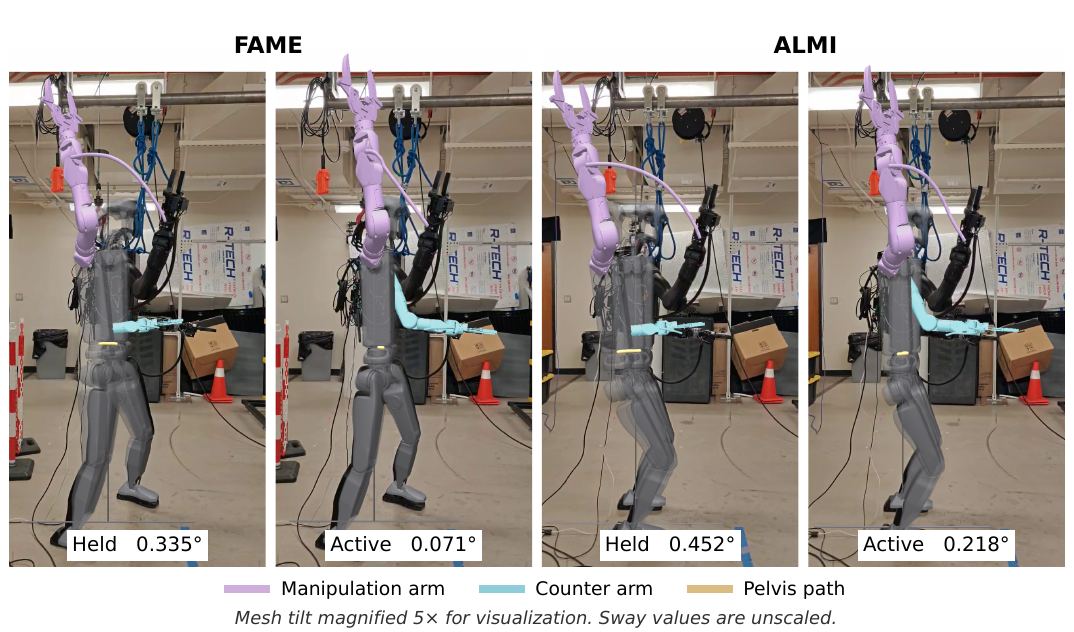}
\caption{The right hand moves diagonally outward and upward over 1.33\,s. For each locomotion
    policy, the counter arm is held in place or actively compensates. The mesh overlays show the
    final arm positions and the paths of both wrists and the pelvis over a photograph of the
    initial pose. For clarity, we magnify tilt fivefold in the mesh only. Labels give the
    measured RMS sway during the motion. Figure~\ref{fig:timing} shows the same four runs over
    time. Figure prepared with AI assistance (see Acknowledgements)}
\label{fig:concept}
\end{figure}

In this paper, we study how the free arm can reduce these motions and stabilize the robot, while
the manipulation command and the learned locomotion policy stay fixed. Because the policy also
responds to the counter arm, the extra motion can reduce or increase torso sway.
Figure~\ref{fig:concept} shows a motion for which the counter arm reduced sway with both
policies.

Specifically, we ask when a counter arm reduces torso sway on a full-size humanoid, the Unitree
\mbox{H1-2}~\cite{unitree2026h1}. Our hypothesis is that it helps when it removes more of the
disturbance left by the locomotion policy than it adds through its own motion. The model in
Sec.~\ref{sec:model} motivates three predictions for the experiments in Sec.~\ref{sec:results}.
\begingroup
\setlength{\leftmargini}{0pt}
\begin{description}
\setlength{\itemsep}{0pt}
\item[H1] \emph{Using the planned arm velocity, the counter arm can reduce sway even when the
legs have torque to spare.} At each instant the counter arm's controller reads the planned
velocity of the manipulation arm, so the counter arm can move with it, while the policy responds
to the disturbance as it develops.
\item[H2] \emph{A counter arm is more likely to help when the prescribed manipulation-arm motion
produces substantial sway.} We expect a benefit when the sway during that motion with the
counter arm held exceeds the sway associated with the counter arm's own motion.
\item[H3] \emph{Lower sway can come with additional torso motion.} The counter arm and the
policy's response to it can increase peak torso angular rate or change the robot's lean.
\end{description}
\endgroup

\subsection{Contributions}
\begin{itemize}
    \item A sufficient condition for the counter arm to reduce sway, derived from a reduction of
    the robot to a double inverted pendulum with a hip.
    \item A hardware evaluation on 20 prescribed trajectories with two learned locomotion
    policies. The counter arm reduced movement sway in 54 of 80 pairs. The effect varied across
    trajectories and could reverse when the policy changed.
    \item A measurement of the tradeoff between sway and peak torso angular rate. In 44 of the
    54 pairs with lower sway, peak torso angular rate increased during manipulation.
\end{itemize}

\section{Related Work}
\label{sec:related_work}

\textbf{Arms and upper body as balance actuators.}
Internal angular momentum from lunging or arm ``windmilling'' enlarges the set of states from
which a biped recovers~\cite{pratt2006capture}, and a moment about the CoM lets the centroidal
moment pivot leave the support polygon~\cite{hofmann2009exploiting}.
People, too, raise their arms to shift the CoM after a slip~\cite{marigold2003role}, and a load
carried in one hand changes the posture of the trunk~\cite{zhang2010unilateral}.
Upper-body motion emerges when a whole-body controller regulates centroidal angular
momentum~\cite{wensing2016improved}, and arm motion has enlarged the survivable push
impulse~\cite{nakada2010learning}, cancelled swing-leg moments during
walking~\cite{sobajima2013bipedal,gao2023hybrid} and, generated by a learned arm agent, raised
disturbance-recovery success~\cite{lee2025learning}.
An auxiliary arm has bounded the momentum change rate while the other arm moved fast, in
simulation with frozen legs~\cite{zhang2014balance}.
Other controllers exclude the arms~\cite{lee2012momentum} or rank limb tracking above the
base~\cite{zhang2025wholebody}.
These works address pushes or gait, with a controller that commands the legs; we use one free
arm against the reaction of the other arm's reach, with a fixed locomotion policy that we do not
retrain.

\textbf{Counterbalancing with a second limb.}
Joint motions in the reaction null space impose no momentum on a free
base~\cite{nenchev1999reaction,nenchev2013reaction}; a dedicated balance arm has been proposed
for free-floating space robots~\cite{huang2005dynamic}, and on DLR's Justin the second arm
cancels the reaction wrench on an elastic base~\cite{wimbock2009experimental}.
Mobile and aerial manipulators move the trunk and elbow in the null space, or shift the arm's
center of gravity, to keep the base
stable~\cite{huang1999coordinated,toledofuentes2023tipover,vyas2023nullspace}.
On a legged robot the leg controller responds to the arms as well, which these settings do not
include.

\textbf{Whole-body controllers.}
Learned whole-body controllers track human motion with one policy for the arms, torso, and legs.
BeyondMimic tracks motions and composes them for new tasks through guided
diffusion~\cite{liao2025beyondmimic}, and SONIC scales motion tracking to a large, general
whole-body controller~\cite{luo2026sonic}. ExBody splits the objective within one policy: the
upper body imitates a reference motion while the legs track a commanded
velocity~\cite{cheng2024expressive}. Whole-body model-predictive control plans locomotion and
manipulation in one optimal control problem~\cite{sleiman2021unified}.
The learned controllers track the arm as part of a whole-body motion, which leaves limited
control over the exact path of the hand, and model-predictive control needs a model of the whole
robot, which a learned locomotion policy does not provide. In all of them the legs respond to
the arm's motion as it happens; we keep a prescribed arm path and a learned locomotion policy
fixed and use the other arm.

\textbf{Learned locomotion policies under upper-body motion and loads.}
Model-based humanoids fold hand loads into their balance
references~\cite{harada2003pushing,harada2005humanoid}, and learned controllers handle large
hand forces by training with them~\cite{zhang2026falcon,dong2025hafo,li2025thor}.
Lower-body policies trained against varied upper-body motion let teleoperated humanoids
manipulate while standing and squatting~\cite{ben2025homie,li2025amo}, and SoFTA trains separate
upper- and lower-body policies on the Unitree G1 with a reward for a steady hand during
walking~\cite{li2025softa}.
On the H1-2, FAME conditions a standing policy on the arm configuration and hand
forces~\cite{pudasaini2026fame}, and ALMI's locomotion policy carried a 5\,kg box under
teleoperation~\cite{shi2026adversarial}.
Here the manipulation trajectory and the locomotion policy are fixed, leaving the opposite arm
available to influence torso motion.

\section{A Model of Counterbalancing}
\label{sec:model}

\begin{figure}[t]
\centering
\includegraphics[width=\textwidth]{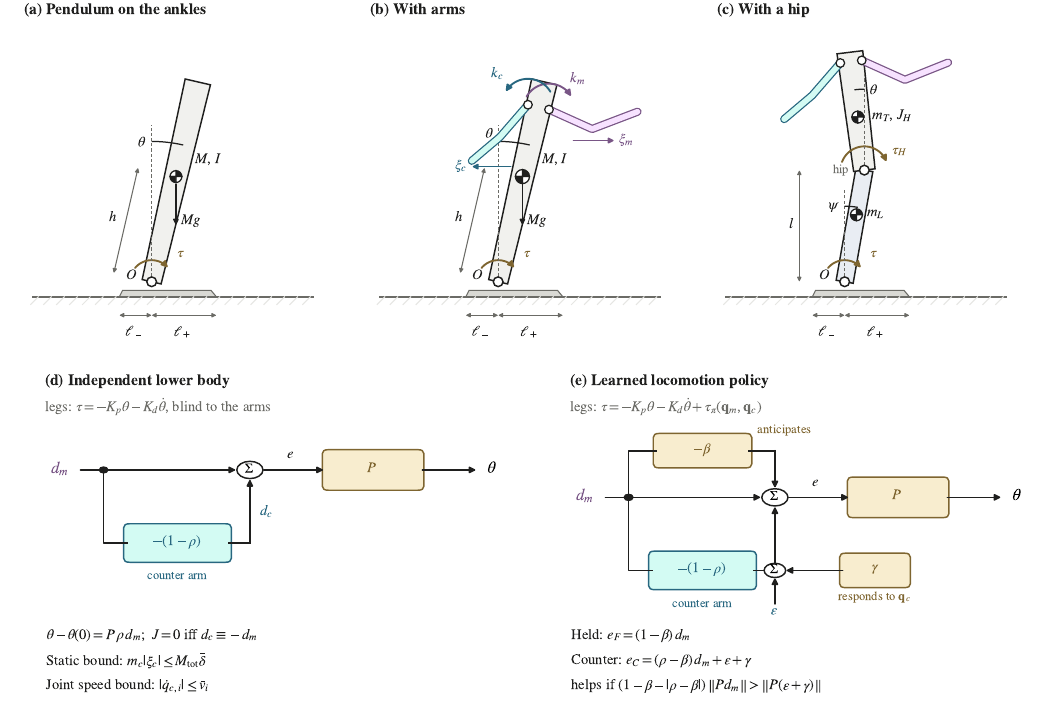}
\caption{The three steps of the model reduction (a--c) and two models of the lower-body response
    (d, e). (a) The robot above the ankles as one body of mass $M$, inertia $I$ about the ankle
    axis $O$ and CoM height $h$, tilted by $\theta$; the legs apply the ankle torque $\tau$,
    bounded by the sole ($\ell_-$, $\ell_+$, to scale). (b) The arms as internal movers that
    displace their CoM by $\xi_a$ and carry momentum $k_a$. (c) The body split at the hip: the
    legs tilt by $\psi$, the trunk with the arms by $\theta$, and the hip motors apply $\tau_H$.
    (d) On a lower body blind to the arms, the tilt is the closed loop $P$ acting on the share
    $\rho$ of the moving arm's disturbance $d_m$ that the counter arm leaves. (e) A learned
    locomotion policy anticipates a share $\beta$ of $d_m$ and responds to the counter arm
    ($\gamma$), which adds its own feedback-driven disturbance $\varepsilon$; the sway is the
    response of $P$ to the residual $e$, (\ref{eq:residual})--(\ref{eq:helps}). Figure prepared
    with AI assistance (see Acknowledgements)}
\label{fig:model}
\end{figure}

We reduce the robot in three steps (Fig.~\ref{fig:model}a--c), state at each step what can be
proven about the counter arm, and evaluate the result with the parameters of the H1-2
(Table~\ref{tab:params}), taken from its MuJoCo model in the standing pose.
We then add the learned locomotion policy (Fig.~\ref{fig:model}d,e).

\textbf{Conventions.}
We model one horizontal axis at a time, linearized about upright, with flat feet that do not
slip; tilts are positive toward the toes.
The model has a mass of $M=66.5$\,kg above the ankles and a total supported mass of
$M_{\mathrm{tot}}=68$\,kg including the feet.
The ground applies the moment $\tau=-M_{\mathrm{tot}}gx_p$ about the ankle axis $O$, with $x_p$
the center of pressure, so the sole bounds it,
\begin{equation}
-M_{\mathrm{tot}}g\ell_+\le\tau\le M_{\mathrm{tot}}g\ell_- ,
\label{eq:sole}
\end{equation}
with $\ell_+=173$\,mm and $\ell_-=86$\,mm the sole's extent ahead of and behind the ankle; on
the H1-2, $-115\le\tau\le57$\,N\,m.
The two ankle-pitch motors can apply 120\,N\,m together, so the sole, not the motors, limits $\tau$.

\begin{table}[t]
\centering
\caption{H1-2 parameters of the model (MuJoCo model, standing pose; pitch axis, roll in
    parentheses)}
\label{tab:params}
\small
\begin{tabular}{@{}lp{0.78\textwidth}@{}}
\toprule
Above the ankles & $M=66.5$\,kg, $h=0.93$\,m, $I=66.1$ ($67.8$)\,kg\,m$^2$ \\
Legs & $m_L=29.3$\,kg, $c_L=0.60$\,m, $I_L=12.4$ ($13.0$)\,kg\,m$^2$ about $O$; hip at $l=0.82$\,m \\
Trunk with arms & $m_T=37.2$\,kg, $c_T=0.37$\,m above the hip, $J_T=1.4$ ($2.5$)\,kg\,m$^2$ about its CoM, $J_H=6.4$ ($7.5$)\,kg\,m$^2$ about the hip \\
Arms; counter arm & 6.7\,kg each; whole-body CoM shift within its box $\bar\delta=22$\,mm \\
Motors & ankle pitch $2\times60$\,N\,m, hip pitch $2\times200$\,N\,m \\
\bottomrule
\end{tabular}
\end{table}

\subsection{A Pendulum on the Ankles}
\label{sec:pendulum}
We first lump the robot above the ankles into one rigid body (Fig.~\ref{fig:model}a) of mass
$M$, CoM height $h$ and inertia $I$ about $O$, tilted by $\theta$:
\begin{equation}
I\ddot\theta = Mgh\,\theta+\tau+w ,
\label{eq:ip}
\end{equation}
with $w$ an external moment about $O$.
With linear feedback, $\tau=-K_p\theta-K_d\dot\theta$ with $K_p>Mgh$, the tilt is
$\theta-\theta(0)=Pw$, where $P$ maps a moment $u$ to the solution $x$ of $I\ddot x+K_d\dot
x+(K_p-Mgh)x=u$ from rest.
We measure the sway during a reach of duration $T$ by
\begin{equation}
J = s^2 = \tfrac{1}{T}\textstyle\int_0^T\big(\theta(t)-\theta(0)\big)^2\,dt ,
\label{eq:cost}
\end{equation}
so that $J=\|Pw\|^2/T$, with $\|\cdot\|$ the $L_2$ norm on $[0,T]$.
In this planar model, $|\theta(t)-\theta(0)|$ is the angle through which the body's vertical
axis has tilted since movement onset. We use the same angle in three dimensions on the robot.

\subsection{The Pendulum with Arms}
\label{sec:arms}
We now treat the two arms, $a\in\{m,c\}$ (moving and counter), as internal movers on this body
(Fig.~\ref{fig:model}b).
Arm $a$, of mass $m_a$ with CoM height $z_a$, displaces its CoM horizontally by $\xi_a$ from its
reference posture and carries angular momentum $k_a=\mathbf{A}^O_a\dot{\mathbf{q}}_a$ about $O$,
where $\mathbf{A}^O_a$ is its block of the angular momentum map about $O$.
With $L_O=I\dot\theta+\sum_ak_a$, $Mx_{\mathrm{com}}=Mh\theta+\sum_am_a\xi_a$ and $\dot
L_O=gMx_{\mathrm{com}}+\tau$,
\begin{equation}
I\ddot\theta = Mgh\,\theta + \tau + d_m + d_c,\qquad d_a = g\,m_a\xi_a - \dot k_a,
\label{eq:tilt}
\end{equation}
where $d_a$ is arm $a$'s disturbance.
For an arm CoM moving at constant height, splitting $k_a=m_az_a\dot\xi_a+k_a^G$ gives
$d_a=gm_a\xi_a-m_az_a\ddot\xi_a-\dot k_a^G$: the arm disturbs the body through its weight, the
acceleration of its CoM and its spin about that CoM.
In the \emph{held condition}, the counter arm stays in its initial posture, so $d_c\equiv0$.
Because the arms enter (\ref{eq:tilt}) only through $d_m+d_c$, a counter arm with
$d_c\equiv-d_m$ leaves the tilt as it would be without arm motion, for every leg controller that
uses only $\theta$, $\dot\theta$ and time; a locomotion policy that also observes the arm
joints, as FAME and ALMI do, can still respond to the counter arm.

The counter arm achieves $d_c=-d_m$ if it cancels (i) the moving arm's weight shift,
$m_c\xi_c=-m_m\xi_m$, and (ii) its momentum about the support, $k_c=-k_m$.
Its static authority is the whole-body CoM shift it can produce within its excursion box,
$m_c|\xi_c|\le M_{\mathrm{tot}}\bar\delta$. Its dynamic authority is the momentum it can produce
within its joint velocity bounds.
Across the 20 reaches, the manipulation arm shifted the whole-body CoM by at most 13.5\,mm. The
counter arm could shift it by about 22\,mm in its most favorable direction. Static cancellation
was feasible to within 0.4\,mm at every sampled pose.
We solved (ii) by bounded least squares along each trajectory at the hardware's speed
(Sec.~\ref{sec:setup}) using the nominal velocity bounds and excursion box.
On the ten reaches with peak $|k_m|$ up to about 1.15\,kg\,m$^2$/s, the peak residual momentum
was less than 0.6\% of the moving arm's peak momentum. On the ten above 1.30\,kg\,m$^2$/s, the
residual was 47--87\%.
On a lower body that ignores the arms, exact cancellation of both the weight shift and angular
momentum would eliminate the sway induced by the reach. The numerical results suggest that the
counter arm approaches full momentum cancellation on smaller disturbances, while its limited
authority leaves a larger residual on more demanding reaches.
Under the same bounds, targeting horizontal CoM velocity and centroidal angular momentum
separately left a peak residual angular momentum about the ankles of 2--60\% of the manipulation
arm's peak.

\begin{proposition}[authority as impulse]
\label{prop:impulse}
Over a reach of duration $T$ in which the counter arm starts and ends at rest,
$\big|\int_0^Td_c\,dt\big|\le gM_{\mathrm{tot}}\bar\delta\,T$, whereas the ankle can supply up
to $M_{\mathrm{tot}}g\ell_\pm T$.
\end{proposition}
\begin{proof}
Integrate $d_c=gm_c\xi_c-\dot k_c$: the momentum term contributes $k_c(0)-k_c(T)=0$, and
$|m_c\xi_c|\le M_{\mathrm{tot}}\bar\delta$.
\end{proof}
The counter arm's momentum thus only redistributes the disturbance in time, and only its weight
shift can hold a moment: on the H1-2, $gM_{\mathrm{tot}}\bar\delta\approx15$\,N\,m against the
sole's 57--115\,N\,m.
A reach is also a small disturbance to balance: in the pendulum--flywheel
approximation~\cite{pratt2006capture}, the largest reach moves the capture point by 10\,mm and
the counter arm's weight shift by at most 22\,mm, against a sole that extends 86 and 173\,mm
from the ankle.
A counter arm thus matters for sway, not for falling.

\subsection{The Pendulum with a Hip}
\label{sec:hip}
The legs of the H1-2 carry 44\% of its mass, and the trunk turns about the hip.
We therefore split the body at the hip (Fig.~\ref{fig:model}c): the legs tilt by $\psi$ about
the ankle, and the trunk, which carries the arms, tilts by $\theta$ about the hip at height $l$.
The signed trunk angle $\theta$ represents the corresponding component of pelvis tilt measured
in Sec.~\ref{sec:setup}.
The hip motors apply $\tau_H$ to the trunk and $-\tau_H$ to the legs.
Linearized, the momentum balance of the whole robot about $O$ and that of the trunk about the
moving hip are
\begin{align}
I_\psi\ddot\psi+I_{\psi\theta}\ddot\theta &= K_\psi\psi+g\,m_Tc_T\,\theta+\tau+d^O,\label{eq:dipO}\\
m_Tc_Tl\,\ddot\psi+J_H\ddot\theta &= g\,m_Tc_T\,\theta+\tau_H+d^H,\label{eq:dipH}
\end{align}
with $I_\psi=I_L+m_Tl(l+c_T)$, $I_{\psi\theta}=J_T+m_Tc_T(l+c_T)$, $K_\psi=g(m_Lc_L+m_Tl)$,
$J_H=J_T+m_Tc_T^2$, $d^O=d_m+d_c$ the arms' disturbance about the ankle and
$d^H=\sum_a(gm_a\xi_a-\dot k_a^H)$ their disturbance about the hip, with $k_a^H$ arm $a$'s
momentum about the hip; the two differ by the arms' horizontal force at the hip's height,
$d^O=d^H-l\sum_am_a\ddot\xi_a$.
With $\psi\equiv\theta$, (\ref{eq:dipO}) reduces to (\ref{eq:tilt}).
Since $\tau_H$ does not appear in (\ref{eq:dipO}), a sustained moment on the robot must be
balanced by $\tau$, within (\ref{eq:sole}), and by gravity acting on a shifted CoM, whatever the
hip does.

\begin{proposition}[the legs can hold the robot still if they know the disturbance]
\label{prop:still}
The legs and trunk stay at rest under any arm motion if and only if $\tau=-d^O$ and
$\tau_H=-d^H$, in addition to the torques that hold the pose.
\end{proposition}
\begin{proof}
Set $\psi$ and $\theta$ constant in (\ref{eq:dipO})--(\ref{eq:dipH}).
\end{proof}
On the H1-2, $|d^O|$ is of order 10\,N\,m, against 57--115\,N\,m at the sole and 400\,N\,m at
the hips: the legs could hold the trunk still on every reach.
A locomotion policy observes the arm joints, not the planned reach, and acts through feedback as
the disturbance develops; a counter arm adds no ankle torque, but it can act on the planned
reach and, within its static authority, offset part of the moving arm's weight.

\begin{proposition}[the hip trades tilt for translation]
\label{prop:hip}
Let the hip hold the trunk's tilt, $\tau_H=-gm_Tc_T\theta-K_\theta\theta-D_\theta\dot\theta$,
and let the ankle stabilize the legs.
Then, from (\ref{eq:dipH}),
\begin{equation}
J_H\ddot\theta+D_\theta\dot\theta+K_\theta\theta=d^H-m_Tc_Tl\,\ddot\psi,
\label{eq:hipfilter}
\end{equation}
so over any finite frequency band the trunk's tilt vanishes as $K_\theta\to\infty$, while the
legs, carrying a trunk that translates without tilting, take up $d^O$ through (\ref{eq:dipO}).
\end{proposition}
With a compliant hip, the trunk, whose inertia about the hip is a tenth of the robot's about the
ankle, takes up the disturbance: absorbing the largest reach's momentum, it would turn at
$17^\circ$/s, against $1.6^\circ$/s for the robot as one body.
How much the torso tilts during a reach is therefore set as much by the stiffness with which the
policy holds the trunk at the hip as by the reach.

\subsection{The Learned Locomotion Policy}
\label{sec:policy}
We return to the single body and write the policy (Fig.~\ref{fig:model}e) as
$\tau=-K_p\theta-K_d\dot\theta+\tau_\pi$, where $\tau_\pi$ is the part of the policy's torque
that depends on the arm configuration it observes.
In the held condition, $\tau_\pi=-\beta d_m$, where $0\le\beta\le1$ is the share of the
disturbance the policy anticipates. With the counter arm active, $\tau_\pi=-\beta d_m+\gamma$,
where $\gamma$ is the policy's response to the counter arm's motion.
In steady state the lean is $\theta_\infty=(g\sum_a m_a\xi_a+\tau_\pi)/(K_p-Mgh)$. The counter
arm can shift the lean only within its static authority, and not at all once it returns to its
posture.
We write the counter arm as $d_c=-(1-\rho)d_m+\varepsilon$, where $\varepsilon$ is the
disturbance from its feedback and posture terms; $\beta$ and $\rho$ are scalars for simplicity.
The residual disturbances are
\begin{equation}
e_F=(1-\beta)\,d_m,\qquad e_C=(\rho-\beta)\,d_m+\varepsilon+\gamma ,
\label{eq:residual}
\end{equation}
and since $\sqrt{TJ}=\|Pe\|$, the triangle inequality yields two conditions.
\begin{proposition}[when the counter arm helps]
\label{prop:helps}
The counter arm reduces sway if
\begin{equation}
\big(1-\beta-|\rho-\beta|\big)\,\|Pd_m\| > \|P(\varepsilon+\gamma)\| ,
\label{eq:helps}
\end{equation}
and it increases sway if $\big(1-\beta+|\rho-\beta|\big)\|Pd_m\| < \|P(\varepsilon+\gamma)\|$.
The same holds for the pendulum with a hip, with $P$ the closed loop from $(d^O,d^H)$ to
$\theta$, the disturbances as vectors and the same scalar gains $\beta$ and $\rho$ for both
components.
\end{proposition}
\begin{proof}
$\|Pe_C\|\le|\rho-\beta|\,\|Pd_m\|+\|P(\varepsilon+\gamma)\|$ and
$\|Pe_C\|\ge\|P(\varepsilon+\gamma)\|-|\rho-\beta|\,\|Pd_m\|$, compared with
$\|Pe_F\|=(1-\beta)\|Pd_m\|$; both steps use only the linearity of $P$ and the triangle
inequality.
\end{proof}
The counter arm can only remove what the policy leaves, $(1-\beta)d_m$, up to its authority
($\rho$), net of the disturbance it causes ($\varepsilon+\gamma$).
Where the policy anticipates most of the disturbance ($\beta>\tfrac12$) and the counter arm
cancels it fully ($\rho\approx0$), the two cancel it twice, and the left side of
(\ref{eq:helps}) is negative.
A policy that anticipates the combined disturbance of both arms avoids double cancellation.
\begin{proposition}[anticipation of the net disturbance]
\label{prop:consistent}
If the policy anticipates the arms' net disturbance, $\tau_\pi=-\beta(d_m+d_c)$, the counter arm
reduces sway whenever $|\rho|\,\|Pd_m\|+\|P\varepsilon\|<\|Pd_m\|$, for every $\beta<1$.
\end{proposition}
\begin{proof}
The residual is $(1-\beta)(\rho d_m+\varepsilon)$, so
$\|Pe_C\|\le(1-\beta)(|\rho|\,\|Pd_m\|+\|P\varepsilon\|)<\|Pe_F\|$.
\end{proof}
When the policy anticipates the combined disturbance of both arms, it compensates only for what
the counter arm leaves behind. Sway can still increase if the counter arm's feedback and posture
corrections introduce more motion than it removes.

For a learned policy, $P$, $\beta$ and $\gamma$ are unknown. We can express the conditions in
terms of two sways. The first is the sway in the held condition, $s_F=\|Pe_F\|/\sqrt
T=(1-\beta)\|Pd_m\|/\sqrt T$. The second is the sway due to the counter arm and the policy's
response to it alone, $s_\varepsilon=\|P(\varepsilon+\gamma)\|/\sqrt T$.
\begin{proposition}[a rule from two sways]
\label{prop:rule}
For $\beta<1$ and $s_\varepsilon>0$, let $\Gamma=s_F/s_\varepsilon$ and
$r=|\rho-\beta|/(1-\beta)$, the share of what the policy leaves that the counter arm misses
($\rho>\beta$) or cancels a second time ($\rho<\beta$).
The counter arm reduces sway if $\Gamma(1-r)>1$ and increases it if $\Gamma(1+r)<1$.
\end{proposition}
\begin{proof}
Divide both conditions of Proposition~\ref{prop:helps} by $\sqrt T$ and write
$(1-\beta\mp|\rho-\beta|)\|Pd_m\|=(1\mp r)\sqrt T\,s_F$.
\end{proof}
Where the counter arm cancels exactly what the policy leaves ($\rho=\beta$, $r=0$), the sway
with the counter arm is $s_\varepsilon$, so $s_\varepsilon$ can be measured as the sway with the
counter arm on reaches it cancels.
For small $r$, the approximate cutoff is $\Gamma=1$. We expect the counter arm to help when the
manipulation arm with the counter arm held produces more sway than the counter arm does by
itself.
On hardware we observe the response to both arms together. We therefore estimate $s_\varepsilon$
from other paths and test the resulting ratio in Sec.~\ref{sec:sway}.

The model motivates the three predictions introduced in Sec.~\ref{sec:introduction}.
Propositions~\ref{prop:impulse} and \ref{prop:still} motivate H1. The counter arm can act on the
planned motion even if the ankles have enough torque to oppose the disturbance. We therefore
examine both the margin to the ankle moment limits and the timing of the ankle response.
H2 follows from Proposition~\ref{prop:rule}: if $\varepsilon+\gamma$ does not grow with the
disturbance, the counter arm should help on reaches with a large disturbance and not on reaches
with a small one, where the policy has little left to reject.
H3 is motivated by the additional disturbance $\varepsilon+\gamma$. The counter arm and the
policy's response to it can introduce faster torso motion even when sway falls. The counter
arm's weight shift and the policy's response can also change the robot's lean. Since the
controller regulates only horizontal components of momentum, rotation about the vertical remains
unconstrained.

\section{Controller and Experimental Setup}
\label{sec:setup}

\subsection{Controller}
\begin{figure}[t]
\centering
\includegraphics[width=.94\linewidth]{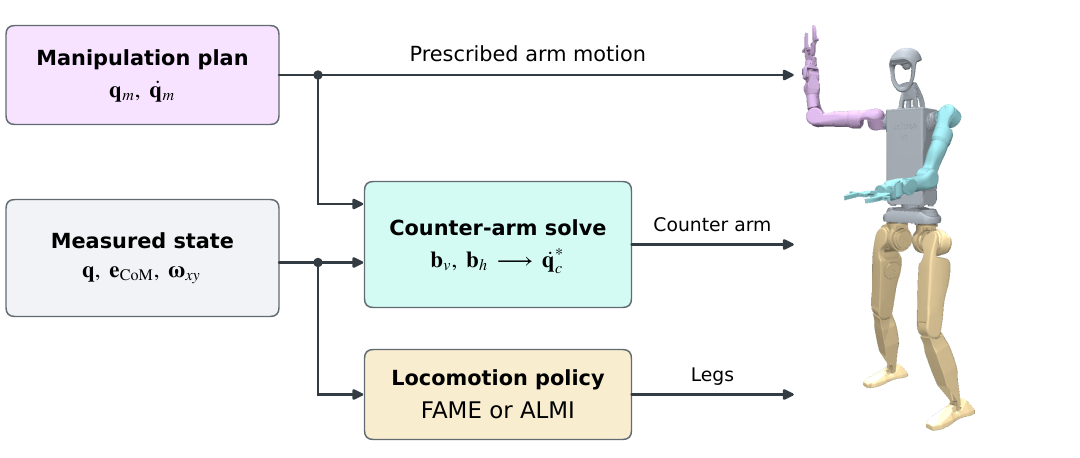}
\caption{Control of the H1-2 during a right-arm motion. The manipulation arm (purple) follows
    the plan. The controller combines the planned velocity with measured feedback to command the
    counter arm (cyan). FAME or ALMI controls the legs (gold). Figure prepared with AI
    assistance (see Acknowledgements)}
\label{fig:controller-setup}
\end{figure}

The manipulation arm follows a prescribed joint trajectory. The locomotion policy controls the
legs throughout the task. In the held condition, the opposite arm stays near its initial
posture. In the active condition, the controller commands its three shoulder joints and elbow.
The counter-arm wrist joints remain at their initial angles (Fig.~\ref{fig:controller-setup}).

At each update, the controller reads the prescribed manipulation-arm position $\mathbf{q}_m$ and
velocity $\dot{\mathbf{q}}_m$ at the current time. It evaluates two maps at the measured
configuration $\mathbf{q}$. For arm $a\in\{m,c\}$, $\mathbf{J}_a$ maps joint velocity to the
arm's contribution to horizontal whole-body CoM velocity. The map $\mathbf{A}^{\mathrm{CoM}}_a$
gives the two horizontal components of angular momentum about the whole-body CoM. The
superscript distinguishes this map from the ankle-based map $\mathbf{A}^O_a$ in
Sec.~\ref{sec:model}.

The controller asks the counter arm to oppose both contributions from the manipulation arm.
During manipulation, the target CoM velocity contribution $\mathbf{b}_v$ and angular momentum
contribution $\mathbf{b}_h$ are
\begin{equation}
\begin{aligned}
    \mathbf{b}_v &= -\mathbf{J}_m\dot{\mathbf{q}}_m-k_v\mathbf{e}_{\mathrm{CoM}},\\
    \mathbf{b}_h &= -\mathbf{A}^{\mathrm{CoM}}_m\dot{\mathbf{q}}_m+k_\omega\boldsymbol{\omega}_{xy}.
\end{aligned}
\end{equation}
The first term in each target provides feedforward from the planned motion. The second adds
feedback. The vector $\mathbf{e}_{\mathrm{CoM}}$ measures the change in horizontal CoM position
relative to the support center since the start of the motion. The torso gyroscope supplies the
angular velocity $\boldsymbol{\omega}_{xy}$ in the model frame. We used $k_v=2$ and
$k_\omega=0.2$. The controller leaves angular momentum about the vertical unconstrained.

The four counter-arm joints must balance these targets against a return to the initial posture
$\mathbf{q}_{c,0}$. The desired return velocity is
$\mathbf{b}_q=k_q(\mathbf{q}_{c,0}-\mathbf{q}_c)$, with $k_q=1\,\mathrm{s}^{-1}$.

We obtain the counter-arm joint velocities by solving the bounded least-squares
problem~\cite{lee2012momentum,zhang2014balance}
\begin{equation}
\begin{aligned}
    \dot{\mathbf{q}}_c^\star
    &=\underset{\dot{\mathbf{q}}_c\in\mathcal{V}}{\arg\min}\,\mathcal{L}(\dot{\mathbf{q}}_c),\\
    \mathcal{L}(\dot{\mathbf{q}}_c)
    &=\frac{\|\mathbf{J}_c\dot{\mathbf{q}}_c-\mathbf{b}_v\|^2}{v_s^2}
    +2\frac{\|\mathbf{A}^{\mathrm{CoM}}_c\dot{\mathbf{q}}_c-\mathbf{b}_h\|^2}{h_s^2}\\
    &\quad+0.02\frac{\|\dot{\mathbf{q}}_c-\mathbf{b}_q\|^2}{r_s^2}
    +10^{-4}\frac{\|\dot{\mathbf{q}}_c\|^2}{r_s^2}.
\end{aligned}
\end{equation}
The first two terms penalize balance errors. The third favors a return to the initial posture.
The last discourages large joint velocities. We normalize the residuals with $v_s=0.1$\,m/s,
$h_s=1$\,kg\,m$^2$/s and $r_s=1$\,rad/s.

The feasible set $\mathcal{V}$ limits joint speed and excursion from $\mathbf{q}_{c,0}$. The
model in Sec.~\ref{sec:arms} uses the controller's nominal speed limits of
$(2.6,3.2,2.6,1.5)$\,rad/s for shoulder pitch, roll, yaw and elbow, respectively. For safety
during the hardware experiments, we imposed lower hard limits of $(0.9,0.9,1.0,1.0)$\,rad/s on
the commanded joint speeds. The excursion limits were $(0.75,0.58,0.40,0.58)$\,rad in both
cases. The controller uses $\dot{\mathbf{q}}_c^\star$ to update the counter-arm target and
passes the manipulation-arm command through unchanged.
We updated the counter-arm command at 30\,Hz. After the manipulation ended, we reduced the
balance targets and their weights linearly to zero over 0.5\,s while retaining posture control.

\subsection{Measures}
We reconstructed the pelvis orientation from the torso IMU and the measured waist angle. Let
$\mathbf{z}(t)$ be the unit vector along the pelvis vertical axis in world coordinates. Its
angle from the initial direction is $\alpha(t)$. Our primary outcome was the RMS of this angle
over the prescribed motion of duration $T$,
\[
    \alpha(t)=\arccos\!\big(\mathbf{z}(0)^\top\mathbf{z}(t)\big),\qquad
    s=\left(\frac{1}{T}\int_0^T\alpha(t)^2\,dt\right)^{1/2}.
\]
This extends (\ref{eq:cost}) to motion in any direction. For example, a pelvis that leans
forward and then to the side can move through a substantial angle while keeping the same
inclination from upright.

We used each run's first recorded pose as its initial pose. The first sample arrived
2.4--3.6\,ms after movement onset. We treated the pose as constant from $t=0$ to that first
sample. If no sample fell at $T$, we linearly interpolated the deviation between the two
adjacent samples. For all movement RMS measures we integrated the squared deviation by the
trapezoidal rule using the recorded times and both endpoints.

We measured inclination from upright by the unsigned angle $\iota(t)$ between $\mathbf{z}(t)$
and the world vertical. Peak tilt deviation was $\max_t|\iota(t)-\iota(0)|$ over the full
recording, including the 10\,s hold. Residual lean was $\lambda=\bar\iota_{\rm end}-\iota(0)$,
where $\bar\iota_{\rm end}$ is the mean over the final second. Peak torso angular rate was the
largest norm of the three-axis gyroscope reading. We computed it over the full recording and
separately during manipulation.

To examine how the trunk moved relative to the legs, we resolved pelvis tilt into pitch and
roll. We used forward kinematics to measure the tilt of the line from the ankle midpoint to the
pelvis. Subtracting that tilt from pelvis tilt gives the relative hip angle of
Sec.~\ref{sec:hip}. For each signal we took the RMS magnitude of its two-component change from
onset during manipulation. We used this two-component measure of pelvis tilt when comparing hip
and leg motion with pelvis motion. We also measured the RMS horizontal displacement of the
whole-body CoM relative to the feet over the same interval.

We used AI coding tools to write and run the code that processes the recordings, computes these
measures and the statistical tests, and draws the plots. The Acknowledgements list the tools.

\subsection{Hardware}
\begin{figure}[t]
\centering
\includegraphics[width=\linewidth]{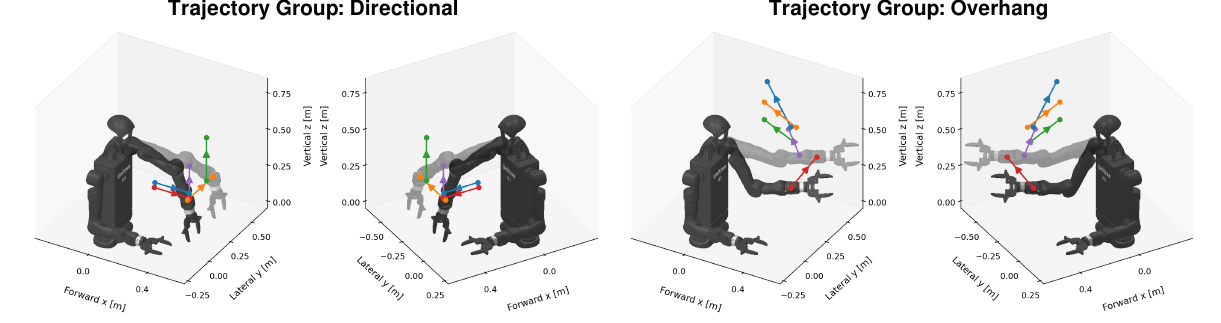}
\caption{Wrist paths for directional and overhang motions. Each group shows five paths for the
    left arm and five for the right, with arrows indicating the direction of motion. The solid
    and translucent arms show the starting and final poses, respectively, for a forward and
    upward push (directional) and a sideways sweep (overhang). Figure prepared with AI
    assistance (see Acknowledgements)}
\label{fig:hardware-paths}
\end{figure}

We tested the controller on a Unitree H1-2 with two-finger grippers. We used FAME and ALMI to
control only the legs during standing manipulation~\cite{pudasaini2026fame,shi2026adversarial}.
For each policy, we prescribed the same 20 straight-line manipulation trajectories
(Fig.~\ref{fig:hardware-paths}). Ten directional paths included diagonal, horizontal, and
front-to-back motions. Ten overhang paths kept the wrist pitched downward in front of the torso.
Each family comprised five motions on each side. Path durations ranged from 1.20 to 1.39\,s.

For each path and locomotion policy, we ran the held condition first and the active condition
second. We reversed this order in the second repetition. This gave 80 pairs (160 runs). All
recordings covered the movement and the following 10\,s. We checked recovery using terminal
angular rate (at most 0.05\,rad/s) and residual rotation drift (at most $3^\circ$). To detect
continued drift, we checked whether rotational drift increased faster than $2^\circ$/s over the
final 0.5\,s and showed an increasing trend over the final 2\,s. All runs passed.

Table~\ref{tab:paired-sway} gives condition medians and counts each held--active pair once. We
subtracted the held value from the active value in each pair. For inference, we averaged these
differences across repetitions within each path. For the pooled analysis we also averaged across
policies on the same path. We applied two-sided Wilcoxon signed-rank tests to these path
averages. The reported $p$-values are exploratory and unadjusted for multiple comparisons.

\section{Results}
\label{sec:results}

\subsection{H1: Planned Arm Motion and Leg Response}
\textbf{The ankle moment stayed within the support limits.} We estimated the net ankle pitch
moment from the two ankle-pitch motor torque estimates. During manipulation it ranged from
$-86.2$ to $-21.0$\,N\,m across all 160 runs. The modeled support limits are $-115$ and
$+57$\,N\,m. Even in the most demanding run, the estimated ankle pitch moment remained about
29\,N\,m inside the modeled support limit at the front edge of the feet.

\textbf{The ankle response generally followed the arm disturbance.} We reconstructed the net
pitch disturbance from the recorded arm joint positions and velocities. We held the rest of the
robot model at its initial posture. We defined lag as the time shift that maximized the
correlation between the net arm disturbance and the opposing change in ankle pitch moment. We
searched shifts of up to 0.70\,s in either direction over the movement and the following second.
A positive lag means the ankle moment followed the arm disturbance. Of the 155 runs with a
correlation above 0.6, 143 had a positive lag. The median lag was 0.34\,s. With the counter arm
held, 76 of 77 qualifying runs had a positive lag.

\textbf{The counter arm often reduced horizontal CoM motion.} Activating the counter arm reduced
the RMS horizontal displacement of the center of mass relative to the feet in 57 of 80 pairs.
The median displacement was 8.2\,mm with the arm held and 6.1\,mm with it active.

\begin{figure}[t]
\centering
\includegraphics[width=\linewidth]{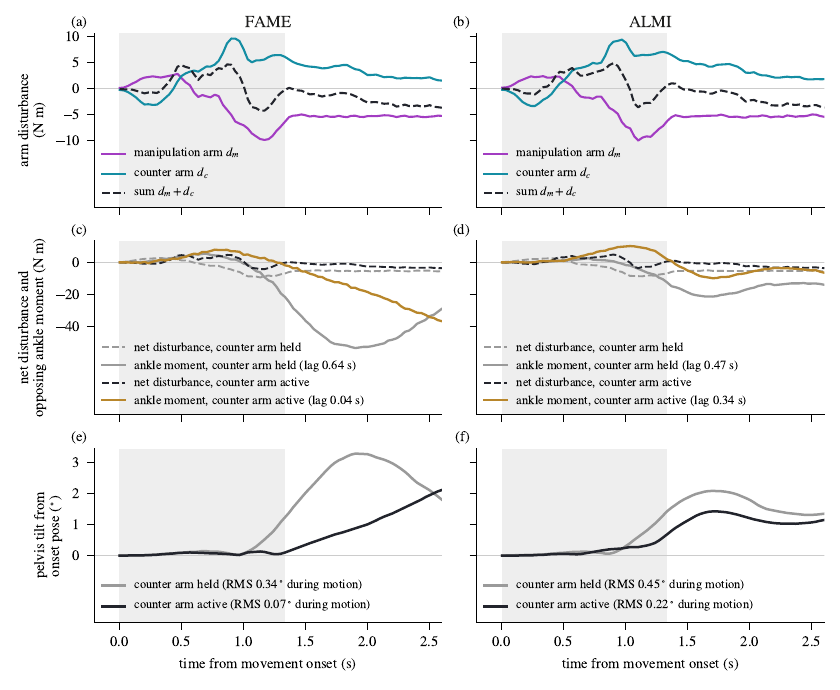}
\caption{First repetition of the right diagonal outward and upward motion with FAME (left) and
    ALMI (right). Time runs from movement onset, and the shading marks the prescribed motion.
    (a, b) Pitch disturbances about the ankles with the counter arm active, reconstructed from
    the recorded arm joints: manipulation arm $d_m$, counter arm $d_c$ and their sum. (c, d) Net
    arm disturbance and opposing change in ankle pitch moment with the counter arm held or
    active. Positive lags indicate that the ankle moment followed the arm disturbance. (e, f)
    Angle $\alpha(t)$ between the pelvis vertical axis and its initial direction. The labels
    give its time-weighted RMS over the shaded interval, the movement sway $s$ in
    Table~\ref{tab:paired-sway}. Figure prepared with AI assistance (see Acknowledgements)}
\label{fig:timing}
\end{figure}

\textbf{The pelvis usually tilted farthest from its initial orientation after the motion ended.}
Figure~\ref{fig:timing} shows one path over time with both policies. The manipulation arm's
disturbance swung from about $+2$ to $-10$\,N\,m during the motion and then settled near
$-5$\,N\,m, the moment of its weight in the final pose. The counter arm opposed it but did not
move in step with it: the counter arm over-cancelled early in the motion, overshot to about
10\,N\,m near its end, and then held an opposing disturbance of 2--6\,N\,m. With the counter arm
held, the pelvis tilted mostly after the motion, by up to $3.3^\circ$ with FAME and $2.1^\circ$
with ALMI. With the counter arm active, the tilt grew more slowly with FAME and peaked lower
with ALMI. The ankle moment changed by 20--50\,N\,m, several times the arm disturbance, so it
mostly supported the leaning body. In 157 of the 160 runs, $\alpha(t)$ peaked after the motion.
The median time of the peak was 0.40\,s after the end of the motion.

We averaged each arm's pitch disturbance from 0.3 to 1.0\,s after the motion. For the
manipulation arm, the median magnitude of this average was 5.8\,N\,m, compared with a median
peak of 8.4\,N\,m during the motion. The counter arm opposed the manipulation arm in 68 of 80
active runs. Its median magnitude was 2.3\,N\,m, within its static authority
(Proposition~\ref{prop:impulse}).

The ankle moment therefore responded mostly to the resulting lean, and its lag does not show
when the locomotion policy began to respond to the arm. The data support the first part of H1:
the legs had torque to spare. They do not show that the counter arm reduced sway by moving in
step with the planned motion. In these recordings it offset part of the manipulation arm's
lasting weight shift, and the experiment tested feedforward and feedback together.

\subsection{H2: Sway During the Manipulation Trajectory}
\label{sec:sway}
Activating the counter arm reduced movement sway in 54 of 80 pairs
(Table~\ref{tab:paired-sway}). After averaging the paired changes over both repetitions and
policies, 12 of the 20 paths showed lower sway. The median change across paths was
$-0.078^\circ$ (interquartile range $-0.178^\circ$ to $+0.054^\circ$). The signed-rank test over
the 20 paths gave $p=0.114$.

Sway fell in 30 of 40 directional pairs and 24 of 40 overhang pairs. The largest difference
between policies occurred on the overhangs. Sway fell in 16 of 20 pairs with FAME and 8 of 20
with ALMI. The median change across the ten overhang paths was $-0.096^\circ$ with FAME and
$+0.057^\circ$ with ALMI.

\begin{table}[t]
\centering\small
\caption{Torso motion with the counter arm held or active (Counter). Held and Counter are
    medians over recordings in each condition. Lower counts pairs with a lower value under
    Counter. Peak tilt deviation and peak angular rate cover the full recording. For residual
    lean, Lower refers to a smaller signed change in inclination. Tests use the mean paired
    difference for each distinct path ($n=20$ overall and $n=10$ per policy and family)}
\label{tab:paired-sway}
\begin{tabular}{@{}lrrrr@{}}
\toprule
Group & Held & Counter & Lower & $p$ \\
\midrule
\multicolumn{5}{@{}l}{\emph{Movement sway $s$ ($^\circ$)}} \\
All & 0.249 & 0.222 & 54/80 & 0.114 \\
FAME, directional & 0.493 & 0.464 & 13/20 & 0.375 \\
FAME, overhang & 0.216 & 0.124 & 16/20 & 0.432 \\
ALMI, directional & 0.454 & 0.249 & 17/20 & 0.014 \\
ALMI, overhang & 0.144 & 0.138 & 8/20 & 1.000 \\
\midrule
\multicolumn{5}{@{}l}{\emph{Peak tilt deviation ($^\circ$)}} \\
All & 0.66 & 0.55 & 51/80 & 0.596 \\
FAME, directional & 2.48 & 2.42 & 7/20 & 0.432 \\
FAME, overhang & 0.79 & 0.67 & 12/20 & 1.000 \\
ALMI, directional & 0.88 & 0.48 & 19/20 & 0.010 \\
ALMI, overhang & 0.25 & 0.15 & 13/20 & 1.000 \\
\midrule
\multicolumn{5}{@{}l}{\emph{Residual lean $\lambda$ ($^\circ$)}} \\
All & 0.26 & 0.31 & 41/80 & 0.083 \\
FAME, directional & 0.45 & 0.91 & 9/20 & 0.160 \\
FAME, overhang & 0.69 & 0.59 & 9/20 & 1.000 \\
ALMI, directional & 0.30 & 0.23 & 13/20 & 0.064 \\
ALMI, overhang & 0.06 & 0.09 & 10/20 & 0.432 \\
\midrule
\multicolumn{5}{@{}l}{\emph{Peak torso rate $\omega_{\max}$ ($^\circ$/s)}} \\
All & 4.26 & 5.74 & 14/80 & $<0.001$ \\
FAME, directional & 6.60 & 7.15 & 5/20 & 0.020 \\
FAME, overhang & 3.93 & 5.39 & 1/20 & 0.002 \\
ALMI, directional & 5.93 & 6.54 & 6/20 & 0.160 \\
ALMI, overhang & 3.25 & 4.94 & 2/20 & 0.010 \\
\bottomrule
\end{tabular}
\end{table}

\begin{figure}[t]
\centering
\includegraphics[width=\linewidth]{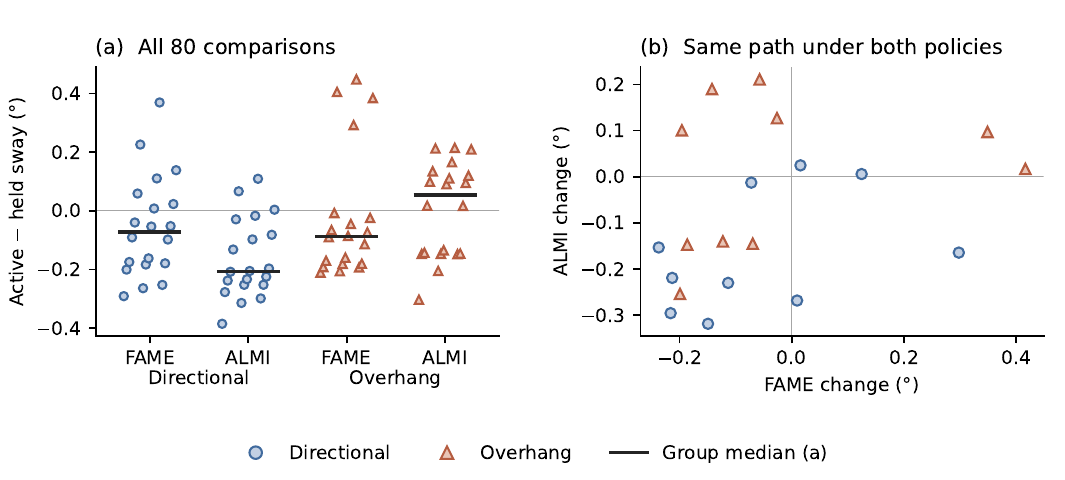}
\caption{Change in movement sway with the counter arm active relative to held. Negative values
    indicate lower sway. (a) Each point is one comparison. Steel blue circles show directional
    paths and terracotta triangles show overhangs in both panels. Black bars mark the median of
    the 20 paired differences in each group in (a). (b) Each point is one trajectory, averaged
    over its two repetitions under each policy. Points above and to the left of zero improved
    with FAME and worsened with ALMI. Points below and to the right show the reverse. Figure
    prepared with AI assistance (see Acknowledgements)}
\label{fig:clean-dependence}
\end{figure}

The two policies sometimes responded differently to the same arm motion
(Fig.~\ref{fig:clean-dependence}b). On all four upward and inner-upward overhang paths, both
repetitions showed lower sway with FAME and higher sway with ALMI. On the left and right
sideways overhangs, sway increased in both repetitions with both policies.

\textbf{Sway fell more often when the estimated ratio exceeded one.} We estimated $\Gamma$ from
the first repetition for each path and policy. The numerator was the sway on that path with the
counter arm held. For the denominator we used the median sway on the other 19 paths with the
counter arm active under the same policy. The manipulation arm also moved on those paths, so
this median only approximates $s_\varepsilon$. Using a single median active sway across all 20
paths for each policy gave the same classification relative to $\widehat{\Gamma}=1$ for all 40
policy--path combinations. On the second repetition, sway fell in 20 of 27 pairs with
$\widehat{\Gamma}>1$ and in 5 of 13 with $\widehat{\Gamma}\leq 1$. On these paths, the first
repetition's measured change was a closer guide to the second than $\widehat{\Gamma}$. Where
sway fell in the first repetition, it fell again in 25 of 29 policy--path combinations, and
where it rose, it rose again in all 11.

The measured effect agreed in sign between policies on 14 of 20 paths, but reversed on the
remaining six. The sway ratio provided less guidance across policies. With $\widehat{\Gamma}$
estimated under FAME, the mean sway change under ALMI was negative on 10 of 16 paths above one
and on 2 of 4 at or below it. With $\widehat{\Gamma}$ estimated under ALMI, the mean change
under FAME was negative on 7 of 11 and on 7 of 9. Where the counter arm lowered sway under one
policy, it lowered it under the other on 10 of 14 paths (FAME to ALMI) and on 10 of 12 (ALMI to
FAME).

These results support H2. In the pooled results across both policies, directional trajectories
produced greater sway with the counter arm held and benefited more often from its activation
than overhang trajectories. The estimated ratio, however, did not consistently identify which
individual paths would benefit.

\subsection{H3: Torso Motion from the Counter Arm}
\textbf{The torso often rotated faster even while it swayed less.}
Peak torso rate rose in 66 of 80 pairs over the full recording (Table~\ref{tab:paired-sway}).
Restricting the rate measurement to the manipulation interval gave a similar result: peak rate
rose in 63 pairs. Among the 54 pairs with lower sway, 44 had a higher peak rate during the
movement itself. Sway measures the size of a tilt deviation, whereas the gyroscope measures the
speed of rotation about all three axes.

\textbf{Hip and leg motion differed between policies.}
With the counter arm active, RMS hip motion relative to the legs was 0.90 times RMS pelvis tilt
with FAME and 0.56 times with ALMI (median within-run ratios). The corresponding ratios with the
arm held were 0.62 and 0.48. Leg tilt under the active condition was 0.55 times pelvis tilt with
FAME and 0.94 times with ALMI. These ratios describe the size of each motion. The hip and leg
rotations can reinforce or oppose each other, so their RMS magnitudes do not add.

The FAME sideways overhangs show how this distinction affects the result. In all four
comparisons, the counter arm increased relative hip motion by $0.18$--$0.39^\circ$ RMS. The
change in leg tilt ranged from $-0.10$ to $+0.06^\circ$. The increase in sway on these paths was
accompanied by a larger change at the hip than in the tilt of the legs.

\textbf{Peak tilt and final lean depended on the motion.}
Peak tilt deviation fell in 19 of 20 ALMI directional pairs and in 7 of 20 FAME directional
pairs. Across all paths, the median peak deviation was $0.66^\circ$ held and $0.55^\circ$ active
($p=0.596$). Final lean increased in 22 of 40 FAME pairs and 17 of 40 ALMI pairs. These results
support H3. The counter arm often reduced sway at the cost of a higher peak torso angular rate.

\section{When to Use the Counter Arm}
\label{sec:guidelines}
For a task that requires a steady torso, the choice of counter-arm motion depends on both the
trajectory and the locomotion policy. On the upward overhangs, activating the counter arm
reduced sway with FAME and increased it with ALMI. On the sideways overhangs, it increased sway
with either policy. Where rapid rotation also matters, peak angular rate provides a second
criterion alongside sway.

Proposition~\ref{prop:rule} gives sufficient conditions for the counter arm to help or hurt.
When $r=0$, the dividing line is $\Gamma=1$. For $0<r<1$, neither condition holds in the
interval $1/(1+r)\leq\Gamma\leq1/(1-r)$. We do not know $r$ for either policy. Even among the 27
pairs with $\widehat{\Gamma}>1$, the counter arm increased sway in seven on the second
repetition.

What a user should measure depends on what has already been run with the same robot, locomotion
policy and setup. For a path already run with the counter arm both held and active, the measured
change is the better guide: in our recordings its sign recurred in 36 of 40 policy--path
combinations. For a path run only with the counter arm held, $\widehat{\Gamma}$ can serve as a
screen. It needs held sway on that path and active sway on other paths with the same policy, and
sway fell in 20 of 27 cases above one against 5 of 13 at or below it. For a path not yet run, we
cannot compute $\widehat{\Gamma}$ until the path has been run once with the counter arm held.
After a change of policy, we recommend measuring both sways again. When we used
$\widehat{\Gamma}$ from the other policy, the outcomes differed little between paths above and
below one, and on the upward overhangs the effect reversed.

\section{Limitations}
\label{sec:limitations}
The hardware evaluation covers one robot, two locomotion policies, and 20 prescribed paths
collected on one day. Each path was repeated under both policies. These repetitions describe
variation on the tested paths. Generalization to other manipulation trajectories remains open.

The tighter joint speed limits on hardware reduce the angular momentum the counter arm can
generate at a given posture. The cancellation estimates in Sec.~\ref{sec:arms} therefore apply
to the nominal model.

We measured sway only during the prescribed motion. In 157 of 160 runs, $\alpha(t)$ reached its
maximum after the motion ended. A reduction in movement sway therefore need not imply a smaller
peak. Peak tilt deviation covers the full recording but measures only the change in inclination
from upright. Peak angular rate includes rotation about the vertical. The ankle timing analysis
uses a reconstructed disturbance and motor torque estimates. The measured lag describes the
relative timing of these signals. Isolating the effect of trajectory feedforward would require
varying the counter arm's access to the planned trajectory while holding its feedback fixed.

\section{Conclusion}
A spare arm can steady the torso of a standing humanoid with a fixed learned locomotion policy,
but not on every motion. Reducing the H1-2 to a pendulum on the ankles, a pendulum with arms and
a pendulum with a hip showed that the counter arm adds little authority: its weight holds at
most 15\,N\,m against the 57--115\,N\,m that the soles allow, and its momentum only
redistributes the disturbance in time. What it can add is a response to the planned reach and,
within its static authority, an offset of part of the manipulation arm's weight. The model gives
sufficient conditions under which the counter arm reduces or increases sway, in terms of the
sway with the counter arm held and the sway that the counter arm causes by itself.

On hardware, the counter arm reduced movement sway in 54 of 80 pairs and on 12 of 20
trajectories. The ankle moment stayed well inside the modeled support limits. The pelvis usually
tilted farthest from its initial orientation after the motion ended, when the counter arm still
opposed part of the manipulation arm's weight shift. On upward overhangs the counter arm helped
with FAME and hurt with ALMI. On sideways overhangs it increased sway with both policies. With
FAME, most of the added motion on these paths was at the hip. Among the 54 pairs with lower
sway, 44 had a higher peak torso angular rate during manipulation.

The first repetition gave an estimate of the sway ratio for each path and policy. Its usefulness
on new paths or with a different policy remains open. Isolating the contribution of the planned
motion would require varying the feedforward term while holding feedback fixed. A second
question is whether the controller can limit peak torso angular rate while retaining the
reduction in sway.

\paragraph*{\color{navy}Author Contributions.} YZ designed the controller, conducted the hardware
experiments, analyzed the data and contributed to writing the manuscript. AR and NC contributed
to the experimental design, theoretical analysis and manuscript writing.

\paragraph*{\color{navy}Financial Support.} This work was supported by the Advanced Research Projects
Agency-Energy (ARPA-E) CIRCULAR Program under cooperative agreement number DE-AR0001966.

\paragraph*{\color{navy}Competing Interests.} Correll is with Realtime Manufacturing, Inc., a company that
has an interest in the work presented here. The other authors declare none.

\paragraph*{\color{navy}Ethical Approval.} Not applicable.

\paragraph*{\color{navy}Acknowledgements.} YZ used OpenAI Codex and NC used Anthropic Claude to assist with
software development, data analysis, figure preparation and manuscript writing.
NC used the model Claude Opus~5.5 through Claude Code in November and December 2026.
Codex (\url{https://openai.com/codex}) and Claude Code (\url{https://claude.com/claude-code})
are available to the public from their providers.
The AI tools assisted in writing and executing code to process experimental recordings, compute
the reported measures, and produce plots and robot model renderings.
The experimental photographs were taken from hardware recordings. No generative image model was
used to create the figures.
All authors reviewed the analyses, figures and manuscript and take full responsibility for the
published work.

\end{document}